\ifdefined\XeTeXversion\else\pdfoutput=1\fi
\documentclass[11pt]{article}

\usepackage[margin=1in]{geometry}
\usepackage[utf8]{inputenc}
\usepackage[T1]{fontenc}
\usepackage{microtype}
\usepackage{amsmath,amssymb}
\usepackage{booktabs}
\usepackage{tabularx}
\usepackage{xcolor}
\usepackage{graphicx}
\usepackage{hyperref}

\hypersetup{
  colorlinks=true,
  linkcolor=blue!60!black,
  citecolor=blue!60!black,
  urlcolor=blue!60!black
}

\title{\textbf{KVBytePack: Diagnosing Byte-Level Prompt-Cache Breaks and Modeling Byte-Exact KV-Cache Compression}}
\author{
  Yu Mao \\
  \url{https://mynotwo.github.io/} \\
  Code: \url{https://github.com/mynotwo/kvbytepack}
}
\date{December 2026}

\begin{document}
\maketitle

\begin{abstract}
Multi-turn AI agent loops repeatedly send large static system instructions, tool schemas, and conversation prefixes across turns. Although inference providers and serving engines discount cached prefix reads substantially, minor serialization changes---such as database \texttt{jsonb} key reordering, per-request timestamps or UUIDs at byte zero, shifting sliding windows, lone content-block array flips, or omitted Anthropic \texttt{cache\_control} breakpoints---silently drop prefix cache hit rates from 75--90\% down to 0\% without raising an error. We present \textbf{KVBytePack} (\texttt{v0.5.0}), a zero-dependency Python SDK, CLI, local development proxy, and GitHub Action that identifies the exact byte offset where multi-turn prompts diverge and applies deterministic fixes before requests reach the model. Together with our built-in 10-turn agent demo, synthetic multi-turn reproductions modeled on six open-source GitHub issues exercise all seven taxonomy break codes: \texttt{kvbytepack fix} automatically resolves five of the six issue patterns (lifting simulated cache hit rates from 0.00\%--66.14\% to 75.81\%--86.88\% with zero remaining breaks), while \texttt{kvbytepack audit} surfaces the unfixable sliding-window history mutation on the sixth (73.29\% observed vs.\ 79.28\% achievable ceiling under manual chunked compaction). In addition, KVBytePack provides an optional byte-exact KV-tensor codec (\texttt{KVZ1}) and a serial offload return-on-investment (ROI) model grounded in paired CPU encode+decode benchmarks: byte-plane splitting plus channel transposition lifts median Zstandard level-1 payload compression on 50 Qwen BF16 cells from $1.29\times$ to $1.60\times$ (and $1.71\times$ best-of-suite), while paired CPU encode+decode measurements on 96 Qwen2.5-0.5B BF16 records show break-even network/storage thresholds against bare raw Zstd-1 of 0.054~GB/s (128 tokens) and 0.100~GB/s (512 tokens) for single-write/single-read complete-record serialization.
\end{abstract}

\section{Introduction}

Autonomous coding and tool-using agents routinely prepend 5,000 to 15,000 tokens of system prompts, tool definitions, and multi-turn history to every model call. Both commercial APIs (OpenAI automatic prefix caching, Anthropic ephemeral \texttt{cache\_control} breakpoints) and self-hosted serving engines (vLLM \cite{kwon2023vllm}, SGLang \cite{zheng2024sglang}) rely on exact prefix matching at the token or byte boundary to reuse Key-Value (KV) state. When any byte early in the serialized request mutates between consecutive turns, the entire suffix misses the prefix cache and incurs full prefill compute and input token billing.

In practice, prompt-cache regressions are silent: responses remain semantically valid, API requests return HTTP~200, and standard JSON diffs miss key-order or wrapper-shape mutations. At the same time, teams operating self-hosted KV offloading ask a complementary byte-level question: when does lossless compression of offloaded BF16 KV tensors reduce end-to-end transfer enough to pay for CPU or GPU codec latency? Building on prior studies of lossless compression over quantized LLM weights \cite{mao2024compressibility,wang2024compression}, we separate byte-exact storage/serialization from lossy eviction methods such as KVzip \cite{kim2025kvzip}.

\begin{figure}[t]
\centering
\includegraphics[width=\textwidth]{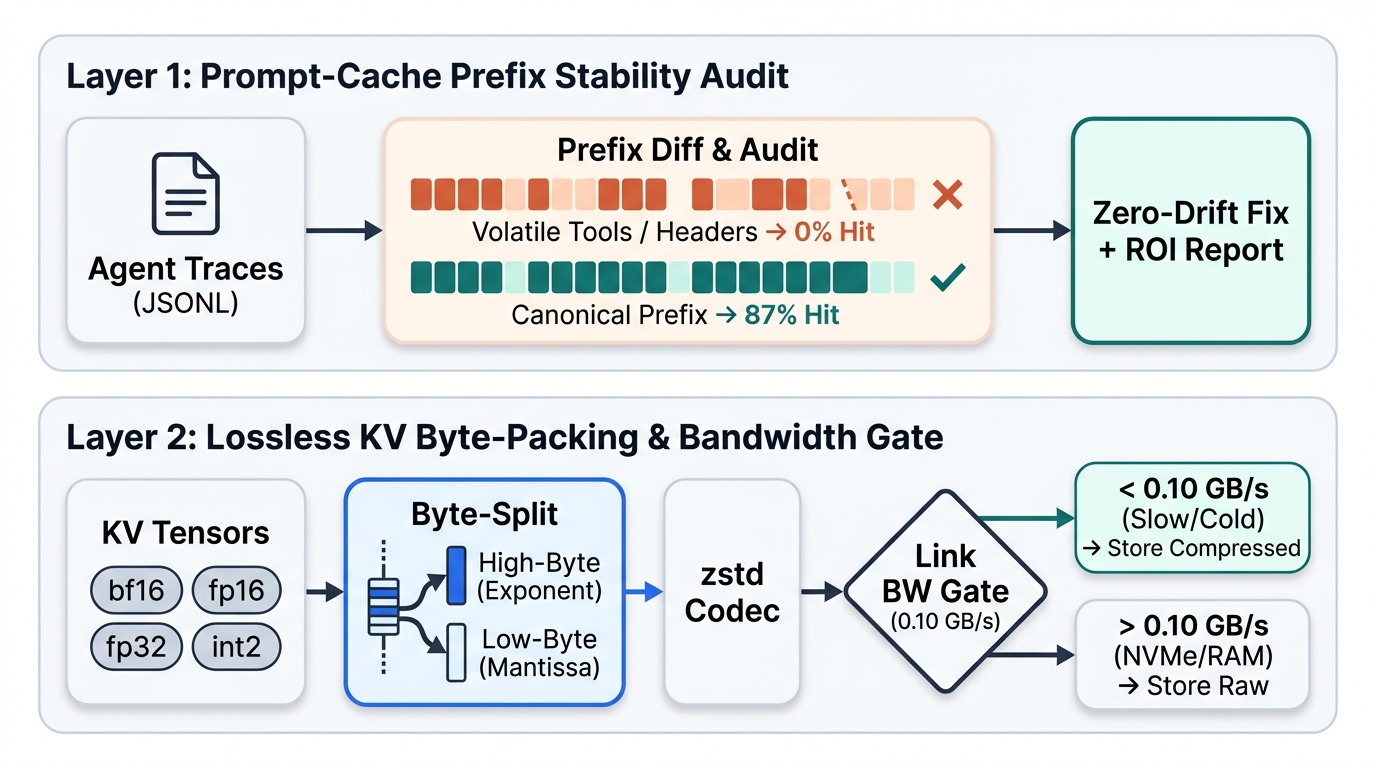}
\caption{Two-layer architecture of KVBytePack. Layer~1 detects byte-level prefix instability in agent traces and canonicalizes requests deterministically. Layer~2 applies byte-plane splitting and Zstandard compression to offloaded KV tensors only when the serial link bandwidth $B$ lies below the measured break-even threshold.}
\label{fig:arch}
\end{figure}

We introduce \textbf{KVBytePack} (\texttt{v0.5.0}), an Apache-2.0 toolkit with two complementary layers (Figure~\ref{fig:arch}):
\begin{enumerate}
  \item \textbf{Zero-dependency prompt-cache auditing and stabilization.} A pure-stdlib package (\texttt{audit}, \texttt{fix}, \texttt{wrap\_openai}, \texttt{wrap\_anthropic}, LiteLLM/LangChain callbacks, local dev proxy, and CI action) that pinpoints byte-level prefix divergence across OpenAI, Anthropic, LiteLLM, Langfuse, and local server logs, and fixes breaks deterministically.
  \item \textbf{Byte-exact KV tensor codec and honest offload ROI modeling.} An optional \texttt{numpy}+\texttt{zstandard} \cite{collet2021rfc8878} codec preserving exact NaN/subnormal bit patterns alongside paired AB/BA CPU encode+decode measurements and an explicit serial cost model that reports negative, always-beneficial, and break-even regimes without omitting envelope overhead.
\end{enumerate}

\section{Prompt-Cache Failure Taxonomy and Stabilization}

\subsection{Seven Break Codes and Audit Semantics}

KVBytePack models provider-specific prefix matching over multi-turn request sequences (JSONL, JSON arrays, Langfuse exports, and LiteLLM proxy spend logs). Six break codes inspect consecutive turns in a session ($\le N-1$ breaks per $N$-turn trace), normalizing the prompt prefix up to the provider's cache boundary and pinpointing the exact byte offset of earliest divergence, whereas \texttt{MISSING\_ANTHROPIC\_\allowbreak CACHE\_CONTROL} audits each request individually ($\le N$ breaks):
\begin{itemize}
  \item \texttt{UNSTABLE\_TOOL\_ORDER}: tool or function definitions change list order across turns.
  \item \texttt{UNSTABLE\_JSON\_KEY\_ORDER}: object keys inside tool schemas, \texttt{tool\_calls[].\allowbreak function.\allowbreak arguments}, or JSON tool results reorder across reloads (e.g., PostgreSQL \texttt{jsonb} or DynamoDB maps).
  \item \texttt{DYNAMIC\_TIMESTAMP\_\allowbreak IN\_PREFIX} and \texttt{VOLATILE\_ID\_IN\_PREFIX}: timestamps (such as \texttt{datetime.now()} or \texttt{Current time:}) or per-request trace/UUID strings appear inside static system or tool blocks.
  \item \texttt{MUTATED\_HISTORY\_PREFIX}: sliding-window trimming drops the oldest turn on each step, shifting every remaining message index and invalidating cached history prefixes.
  \item \texttt{MISSING\_ANTHROPIC\_\allowbreak CACHE\_CONTROL}: static Anthropic system or tool prefixes lack explicit \texttt{cache\_control: \{"type": "ephemeral"\}} breakpoints.
  \item \texttt{UNSTABLE\_CONTENT\_\allowbreak BLOCK\_SHAPE}: a turn alternates between a single-element text-block array (carrying \texttt{cache\_control}) and a plain string once the breakpoint advances to a newer turn.
\end{itemize}

\subsection{Deterministic Fixes and Client Integration}

\texttt{kvbytepack fix} and the runtime SDK wrappers (\texttt{wrap\_openai}, \texttt{wrap\_anthropic}, \texttt{KVBytePack\allowbreak LiteLLMCallback}, \texttt{KVBytePack\allowbreak LangChainHandler}, and \texttt{KVProxyServer}) apply four semantics-preserving rewrites:
\begin{enumerate}
  \item \textbf{Canonical tool and JSON serialization:} sorts tool catalogs deterministically (\texttt{stabilize\_tools}) and sorts JSON object keys inside tool arguments and JSON tool results without modifying array element order.
  \item \textbf{Volatile context hoisting:} strips moving timestamp and request-ID lines from static prefixes and appends them to a trailing \texttt{[Volatile Context]} section on the final user message.
  \item \textbf{Content-block canonicalization:} collapses unmarked single-item text-block arrays to plain strings so moving Anthropic breakpoints do not mutate earlier history bytes.
  \item \textbf{Safe breakpoint placement:} injects Anthropic \texttt{cache\_control} breakpoints on static system and tool boundaries while respecting the 4-breakpoint ceiling and skipping \texttt{thinking}/\texttt{redacted\_thinking} blocks.
\end{enumerate}
For sliding-window trimming (\texttt{MUTATED\_HISTORY\_PREFIX}), a stateless request rewrite cannot restore dropped messages; KVBytePack surfaces the break and recommends chunked compaction boundaries (e.g., compacting every 4 or 8 turns rather than dropping 1 turn per step).

\subsection{Evaluation on Built-In Demo and Six Real-World Issue Patterns}

On the built-in 10-turn \texttt{claude-sonnet-4} coding-agent trace (\texttt{kvbytepack audit --demo}, 27,162 input tokens), observed cache hit rate is 0.00\% (\$0.0815 trace cost) due to 9 \texttt{DYNAMIC\_TIMESTAMP\_IN\_PREFIX}, 10 \texttt{MISSING\_ANTHROPIC\_CACHE\_CONTROL}, 9 \texttt{UNSTABLE\_TOOL\_ORDER}, and 9 \texttt{VOLATILE\_ID\_IN\_PREFIX} breaks. Running \texttt{kvbytepack fix --demo --verify} modifies 10/10 requests, removes all breaks (0 remaining), lifts simulated hit rate to 87.71\%, and cuts trace cost to \$0.0204 (\$0.0610 saved before 4-decimal rounding; achievable ceiling 90.50\% / \$0.0171).

\begin{figure}[t]
\centering
\includegraphics[width=\textwidth]{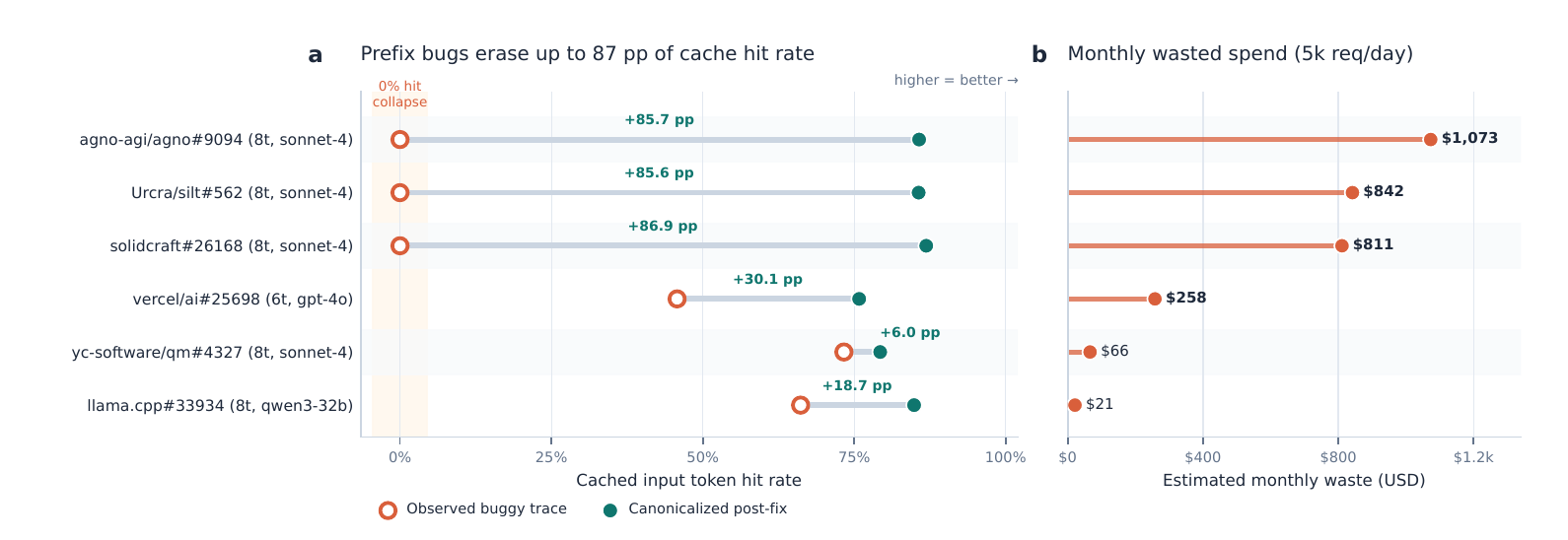}
\caption{Prompt-cache hit collapse and monthly spend waste across six reproduced GitHub issue traces ($5{,}000$ requests/day). (a)~Observed buggy vs.\ post-fix (or achievable for \texttt{yc-software/qm\#4327}) hit rates. (b)~Corresponding estimated monthly wasted input spend in USD.}
\label{fig:sixbugs}
\end{figure}

Table~\ref{tab:sixbugs} and Figure~\ref{fig:sixbugs} report verified outputs of \texttt{examples/\allowbreak cache\_audit/\allowbreak repro\_real\_patterns.py}, which constructs synthetic multi-turn reproductions modeled on six public GitHub issues and scales trace waste linearly to 5,000 requests/day at published API list prices (or reference compute rates for self-hosted \texttt{qwen3-32b} \cite{yang2025qwen3}). Across the five automatically fixable patterns, observed hit rates of 0.00\%--66.14\% rise to 75.81\%--86.88\% after deterministic fixing with zero remaining breaks; for sliding-window trimming (\texttt{yc-software/qm\#4327}), \texttt{fix\_trace} is skipped by design (\texttt{fixable=False}) and \texttt{audit} reports 73.29\% observed vs.\ 79.28\% achievable hit rate under manual chunked compaction.

\begin{table}[t]
\centering
\caption{Six real-world prompt-cache failure reproductions (\texttt{repro\_real\_patterns.py}; \texttt{6t}/\texttt{8t} denote 6- or 8-turn traces). Traces are synthetic multi-turn models of the cited GitHub issues; parenthesized counts give break instances, and monthly waste scales linearly to 5,000 requests/day.}
\label{tab:sixbugs}
\footnotesize
\setlength{\tabcolsep}{4pt}
\begin{tabularx}{\textwidth}{@{}lrr>{\raggedright\arraybackslash}Xr@{}}
\toprule
Issue Pattern & Obs.\ Hit & Post-Fix / Ach. & Detected Break Code(s) & Waste/mo \\
\midrule
\texttt{vercel/ai\#25698} (6t, \texttt{gpt-4o}) & 45.75\% & 75.81\% & \texttt{UNSTABLE\_JSON\_\allowbreak KEY\_ORDER} (4) & \$257.84 \\
\texttt{yc-software/qm\#4327} (8t, \texttt{sonnet-4}) & 73.29\% & 79.28\%$^\dagger$ & \texttt{MUTATED\_HISTORY\_\allowbreak PREFIX} (5) & \$65.96 \\
\texttt{Urcra/silt\#562} (8t, \texttt{sonnet-4}) & 0.00\% & 85.63\% & \texttt{DYNAMIC\_TIMESTAMP\_\allowbreak IN\_PREFIX}, \texttt{VOLATILE\_\allowbreak ID\_IN\_PREFIX} (7, 7) & \$841.79 \\
\texttt{tangency-labs/\allowbreak solidcraft\#26168}$^\ddagger$ (8t) & 0.00\% & 86.88\% & \texttt{MISSING\_ANTHROPIC\_\allowbreak CACHE\_CONTROL} (8) & \$810.86 \\
\texttt{agno-agi/agno\#9094} (8t, \texttt{sonnet-4}) & 0.00\% & 85.71\% & \texttt{DYNAMIC\_TIMESTAMP\_\allowbreak IN\_PREFIX} (7) & \$1,073.14 \\
\texttt{ggml-org/llama.cpp\#33934} (8t, \texttt{qwen3-32b}) & 66.14\% & 84.88\% & \texttt{UNSTABLE\_CONTENT\_\allowbreak BLOCK\_SHAPE} (7) & \$21.35 \\
\bottomrule
\end{tabularx}
\vspace{2pt}
{\footnotesize $^\dagger$Audit-only achievable ceiling (\texttt{fixable=False}): \texttt{kvbytepack fix} cannot reconstruct trimmed turns. $^\ddagger$Co-modeled with \texttt{mediajunkie/piper-morgan-product\#2145} on \texttt{claude-sonnet-4-20250514}.}
\end{table}

\section{Byte-Exact KV-Tensor Codec and Offload ROI}

\subsection{Byte-Plane Transform and Compression Archive}

In IEEE-754 16-bit and 32-bit floats, sign and high-order exponent bits share strong structural correlation across tokens and heads, whereas low-order mantissa bytes resemble uniform noise. Raw byte-stream compressors such as Zstandard \cite{collet2021rfc8878} interleave structured exponent bytes with noisy mantissa bytes every few bytes, weakening context modeling. \texttt{kvbytepack}'s optional tensor codec (\texttt{KVZ1}\footnote{The \texttt{KVZ1} header magic is retained for backward compatibility from the package's pre-\texttt{0.2.0} repository name and is unrelated to SNU's lossy eviction method \texttt{KVzip} \cite{kim2025kvzip}.}) supports two lossless layout permutations over \texttt{[S, D]} tensors before general compression (with an optional native C inverse merge for 16-bit decoding): \texttt{bytesplit} separates each element into per-byte planes, while \texttt{pipeline} applies byte-plane splitting after channel-first \texttt{[D, S]} transposition. Round-trip verification enforces exact bytewise equality, including signed zeros, subnormals, infinities, and raw NaN bit patterns (\texttt{python -m kvbytepack}: 8/8 checks, \texttt{byte\_exact: true}).

Table~\ref{tab:qwen_ratios} and Figure~\ref{fig:codec_roi}(a) summarize historical aggregate payload compression ratios across 50 Qwen cells from \texttt{results/summary.csv} (2 models---\texttt{Qwen2.5-7B} \cite{yang2024qwen25} and \texttt{Qwen3-8B} \cite{yang2025qwen3}---$\times$ 5 context lengths $\{512, 1024, 2048, 4096, 8192\}$ $\times$ 5 input types $\{\text{chinese}, \text{code}, \text{english}, \text{json}, \text{math}\}$, yielding 18,000 non-independent rows derived across shared captures and K/V/KV scopes, \texttt{results/manifest.json}). \texttt{Best Median} sweeps 15 lossless codecs/levels per cell (\texttt{raw\_*} with \texttt{brotli}, \texttt{gzip}, \texttt{lz4}, \texttt{lzma}, \texttt{snappy}, and \texttt{zstd-1/9/19}; \texttt{bytesplit+zstd-1}; \texttt{transpose+zstd-1}; and \texttt{pipeline\_*} with \texttt{lz4}, \texttt{lzma}, and \texttt{zstd-1/9/19}). On BF16 KV tensors, \texttt{bytesplit\_zstd1} and \texttt{pipeline\_zstd1} lift median payload compression from $1.2915\times$ (\texttt{raw\_zstd1}) to $1.5055\times$ and $1.5960\times$, with \texttt{Best Median} reaching $1.7134\times$ (+19.43\% median improvement over best raw baseline). As expected by construction \cite{mao2024compressibility}, all formats of width $\le 1$~byte (\texttt{fp8\_e4m3}, \texttt{fp8\_e5m2}, \texttt{int8}, \texttt{int4}, \texttt{int2}) show 0.0\% uplift from pure element-width \texttt{bytesplit}, whereas \texttt{pipeline\_zstd1} adds small gains on 1-byte formats via channel transposition. Note that \texttt{fp32} reflects post-capture widening from BF16, inflating its compressibility to $3.01\times$--$3.43\times$ via zero-padded mantissa planes.

\begin{table}[t]
\centering
\caption{Median KV-tensor lossless compression ratios across 50 Qwen cells (\texttt{results/summary.csv}). Ratios equal uncompressed bytes divided by compressed payload bytes (excluding \texttt{KVZ1} plane headers) on a repeated-paragraph archive.}
\label{tab:qwen_ratios}
\small
\begin{tabular}{@{}lrrrrr@{}}
\toprule
Format & Cells & Raw Zstd-1 & ByteSplit Zstd-1 & Pipeline Zstd-1 & Best Median (Min--Max) \\
\midrule
\texttt{bf16} & 50 & $1.2915\times$ & $1.5055\times$ & $1.5960\times$ & $1.7134\times$ (1.5169--1.9317) \\
\texttt{fp16} & 50 & $1.3137\times$ & $1.5634\times$ & $1.5752\times$ & $1.7525\times$ (1.5382--2.0856) \\
\texttt{fp32}$^\star$ & 50 & $2.0865\times$ & $3.0107\times$ & $3.1917\times$ & $3.4257\times$ (3.0336--3.8621) \\
\texttt{fp8\_e4m3} & 50 & $1.2568\times$ & $1.2568\times$ & $1.2682\times$ & $1.5606\times$ (1.2956--2.1154) \\
\texttt{fp8\_e5m2} & 50 & $1.5050\times$ & $1.5050\times$ & $1.5307\times$ & $1.9520\times$ (1.5112--2.9283) \\
\texttt{int8} & 50 & $1.1000\times$ & $1.1000\times$ & $1.1021\times$ & $1.2666\times$ (1.1275--1.5429) \\
\texttt{int4} & 50 & $1.5470\times$ & $1.5470\times$ & $1.5470\times$ & $1.9168\times$ (1.2914--2.7552) \\
\texttt{int2} & 50 & $3.7187\times$ & $3.7187\times$ & $3.7187\times$ & $5.0001\times$ (2.9530--7.0009) \\
\bottomrule
\end{tabular}

\vspace{2pt}
{\footnotesize $^\star$\texttt{fp32} values come from post-capture widening of captured checkpoints (\texttt{docs/reproduce.md}).}
\end{table}

\subsection{Paired CPU Codec Latency and Offload Break-Even Model}

Compressed bytes only accelerate KV offloading if transfer savings exceed added serialization work. Using 96 frozen \texttt{Qwen2.5-0.5B} BF16 K/V records across all 24 layers (128- and 512-token prefixes of a single public source file, 48 payloads per sequence length, 12 AB/BA paired rounds recorded on \texttt{macOS~26.3.2 arm64}, Python~3.12.13, NumPy~2.5.4, \texttt{zstandard}~0.25.0 with Zstd runtime~1.5.7 in \texttt{results/cpu\_decode/summary.csv}), Table~\ref{tab:cpu_decode} separates the core pipeline from complete envelope framing (\texttt{layout\_record}) and compares pinned Python/NumPy context-reuse commit \texttt{98f56cc} (\texttt{Before}) against the compiled C \texttt{c-8x8} inverse merge commit \texttt{c6b4d5e} (\texttt{After}), alongside the untouched AB/BA drift control \texttt{raw\_zstd1\_control}. While C inverse merge accelerates \texttt{pipeline\_codec} decode by $1.247\times$ (128~tok) and $1.305\times$ (512~tok), complete \texttt{layout\_record} encode+decode requires $3.304 + 1.864$~ms (128~tok) and $9.774 + 5.580$~ms (512~tok) versus $1.187 + 1.229$~ms and $4.232 + 4.727$~ms for bare raw Zstd-1.

\begin{table}[t]
\centering
\caption{Paired AB/BA CPU codec comparison (\texttt{results/cpu\_decode/summary.csv}, 48 payloads, 12 rounds on Apple Silicon arm64). Timings sum 48-record medians rather than single-request serving latency; \texttt{Encode After} shows compiled-path encode cost used in ROI accounting.}
\label{tab:cpu_decode}
\footnotesize
\setlength{\tabcolsep}{4.5pt}
\begin{tabular}{@{}lrrrr@{}}
\toprule
Tokens / Path & Encode After (ms) & Dec.\ Before (ms) & Dec.\ After (ms) & Paired Dec.\ Speedup (Min--Max) \\
\midrule
128 / \texttt{pipeline\_codec} & 2.671 & 1.637 & 1.312 & $1.247\times$ (1.235--1.256) \\
128 / \texttt{layout\_record} & 3.304 & 2.195 & 1.864 & $1.177\times$ (1.167--1.184) \\
128 / \texttt{raw\_zstd1\_control} & 1.187 & 1.227 & 1.229 & $0.999\times$ (0.995--1.004) \\
512 / \texttt{pipeline\_codec} & 7.863 & 4.943 & 3.789 & $1.305\times$ (1.293--1.318) \\
512 / \texttt{layout\_record} & 9.774 & 6.735 & 5.580 & $1.205\times$ (1.200--1.213) \\
512 / \texttt{raw\_zstd1\_control} & 4.232 & 4.719 & 4.727 & $0.999\times$ (0.992--1.003) \\
\bottomrule
\end{tabular}
\end{table}

\begin{figure}[t]
\centering
\includegraphics[width=\textwidth]{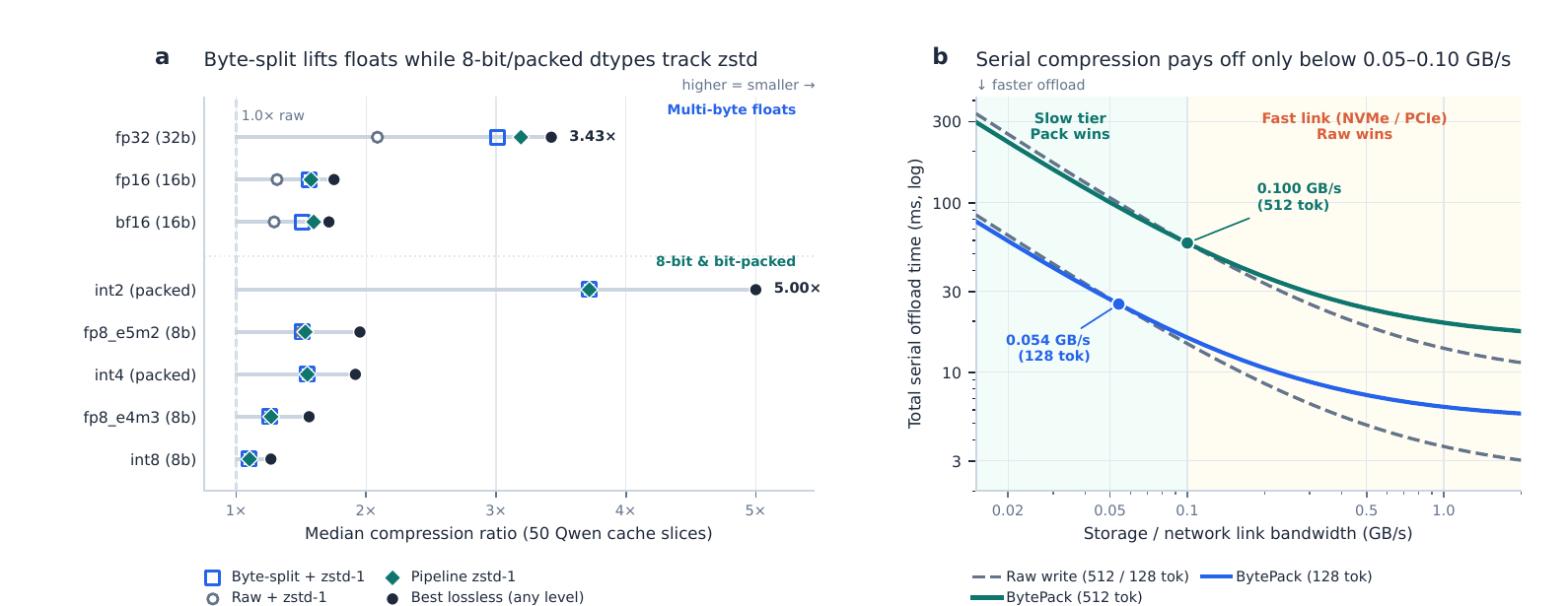}
\caption{KV-tensor lossless compression and serial offload break-even regimes. (a)~Median compression ratios across 50 Qwen cells ($n = 50$ per format; Table~\ref{tab:qwen_ratios}); \texttt{bytesplit} lifts multi-byte floats while formats $\le 1$~byte remain flat without channel transposition. (b)~Serial non-overlapped offload time $T(B)$ comparing complete \texttt{layout\_record} against bare \texttt{raw\_zstd1\_control} across 96 \texttt{Qwen2.5-0.5B} records; shaded crossover thresholds lie well below local PCIe/NVMe speeds.}
\label{fig:codec_roi}
\end{figure}

Under KVBytePack's serial non-overlapped ROI model (\texttt{kvbytepack roi}, \texttt{results/\allowbreak cost\_model/\allowbreak summary.csv}), total offload time at link bandwidth $B > 0$ (in decimal SI~GB/s, $10^9$~B/s) is $T(B) = t_{\text{cpu}} + S / B$. Defining byte savings $\Delta S \triangleq S_{\text{base}} - S_{\text{cand}}$ and extra CPU cost $\Delta t_{\text{cpu}} \triangleq t_{\text{cand}} - t_{\text{base}}$, compression exhibits three sign regimes: (i) if $\Delta S \le 0$ and $\Delta t_{\text{cpu}} \ge 0$, compression never pays off for any $B > 0$; (ii) if $\Delta S > 0$ and $\Delta t_{\text{cpu}} \le 0$, compression always wins; and (iii) if $\Delta S > 0$ and $\Delta t_{\text{cpu}} > 0$, compression beats the baseline iff $B < \Delta S / \Delta t_{\text{cpu}}$. Comparing complete \texttt{layout\_record} against bare \texttt{raw\_zstd1\_control} (whose bare envelope omits metadata and integrity fields) across 12 paired rounds (Figure~\ref{fig:codec_roi}(b)), stored bytes drop from 1,234,526~B to 1,085,457~B at 128 tokens (round-paired CPU encode+decode rises from 2.416~ms to 5.170~ms, yielding a per-round median threshold of \textbf{0.0541~GB/s}, range 0.0536--0.0546~GB/s) and from 4,890,637~B to 4,249,030~B at 512 tokens (CPU time 8.960~ms to 15.351~ms, threshold \textbf{0.1001~GB/s}, range 0.0991--0.1013~GB/s). Consequently, CPU byte-plane compression favors slow WAN or S3 object tiers rather than fast PCIe or NVMe fabrics unless hardware-accelerated GPU codecs are used.

\section{Limitations and Scope}

We note four explicit boundaries of this evaluation:
\begin{itemize}
  \item \textbf{Synthetic bug reproductions:} The six issue studies in Table~\ref{tab:sixbugs} model open GitHub bugs with synthetic multi-turn traces rather than private production logs; monthly dollar projections scale linearly to 5,000 requests/day, and \texttt{yc-software/qm\#4327} reports an audit-only achievable rate rather than an automated rewrite.
  \item \textbf{Historical archive gaps and widening bias:} The 50-cell Qwen aggregate ratios (Table~\ref{tab:qwen_ratios}) come from a historical repeated-paragraph corpus without original tensor byte counts, per-layer compressed byte counts, capture environment/model revisions, timings, or per-blob round-trip verification records (\texttt{results/manifest.json}), omit \texttt{KVZ1} plane-length headers, and include post-capture FP32 widening.
  \item \textbf{Correlated timing corpus and CPU-only serial ROI:} The 96 \texttt{Qwen2.5-0.5B} records reuse overlapping prefixes of a single file across 24 correlated layers, KVBytePack provides no GPU decoder (CPU decompression still transfers expanded bytes over host-to-GPU PCIe and is not a drop-in LMCache/Mooncake/Dynamo backend), \texttt{kvbytepack roi} models serial non-overlapped stages, and tensor byte preservation does not by itself establish whole-model equivalence.
  \item \textbf{Dev proxy scope:} \texttt{KVProxyServer} uses Python's \texttt{ThreadingHTTPServer}, opens one upstream HTTP connection per request, and exposes an unauthenticated \texttt{/\_kvbytepack} dashboard for local development and CI replay rather than internet-facing production traffic.
\end{itemize}

\section{Conclusion}

KVBytePack treats LLM caching efficiency as an end-to-end byte-level contract. At the API layer, deterministic prefix auditing and canonicalization eliminate silent multi-turn cache misses across major LLM providers and agent frameworks with zero runtime dependencies. At the KV storage layer, byte-exact element-width plane splitting paired with honest complete-record CPU measurements identifies the exact bandwidth regime where compression pays off.

\bibliographystyle{plain}
\bibliography{references}

\end{document}